\documentclass[10pt,twocolumn,letterpaper]{article}
\usepackage[pagenumbers]{cvpr}

\usepackage{booktabs}
\usepackage{multirow}
\usepackage{epsfig}
\usepackage{graphicx}
\usepackage{amsmath}
\usepackage{amssymb}
\usepackage{overpic}
\usepackage{enumitem}
\usepackage{layouts}
\usepackage{hyphenat,balance,microtype}
\usepackage[fleqn,tbtags]{mathtools}
\usepackage[detect-weight]{siunitx}
\usepackage{caption, subcaption, textpos}
\usepackage{colortbl}

\usepackage{algorithm}
\usepackage{algorithmic}
\usepackage{verbatim}
\usepackage{listings}
\usepackage{wrapfig}

\definecolor{cvprblue}{rgb}{0.21,0.49,0.74}
\usepackage[pagebackref,breaklinks,colorlinks,allcolors=cvprblue]{hyperref}
\graphicspath{{./images/}}

\newcommand{\tablestyle}[2]{\setlength{\tabcolsep}{#1}
                            \renewcommand{\arraystretch}{#2}
                            \centering
                            \footnotesize}

\title{Just Point Transformers}

\author{Peng-Shuai Wang\\
 Peking University, China\\
 {\tt\small wangps@hotmail.com}
}

\begin{document}

\maketitle

\begin{abstract}
  Point cloud Transformers achieve strong performance but often rely on specialized spatial data structures, sparse convolutions, and multiscale backbones.
   We present Just Point Transformers (JPT), a flat Transformer backbone with fixed spatial resolution and channel width, built from standard attention and tensor operations.
  We aggregate local geometry with progressive patch projections and use cross-attention to reduce the number of tokens processed by the Transformer.
  A single z-order serialization supports both patch projection and attention, while axial 3D rotary positional encoding captures relative geometry without sparse convolutions.
  We evaluate JPT on indoor and outdoor benchmarks for semantic segmentation, instance segmentation, and object detection.
  JPT achieves state-of-the-art segmentation performance on larger datasets with tens of thousands of training samples, including Waymo, nuScenes, and Structured3D.
  It remains competitive on smaller datasets with around $1k$ training samples, such as ScanNet and ScanNet200.
  These results demonstrate that a simple 3D Transformer can deliver strong performance across diverse point cloud understanding tasks.
  Our code and models are available at \url{https://github.com/octree-nn/jpt}.
\end{abstract}

\section{Introduction} \label{sec:intro}

\begin{quote}
\small\itshape
``Simple can be harder than complex: You have to work hard to get your thinking clean to make it simple.''
\par\raggedleft\upshape
--- Steve Jobs
\end{quote}

A central appeal of Transformers is their simplicity: attention and feed-forward layers provide a common building block for language and vision models~\cite{Vaswani2017,Dosovitskiy2021}.
Recent work has applied Transformers to 3D point clouds~\cite{Guo2021,Zhao2021,Wu2022,Li2023Plain,Robert2023SuperpointTransformer,Cheng2022,Lai2022,Yang2023Swin3D,Park2022,Sun2022,Wang2023DSVT,Liu2023FlatFormer,Wang2023,Wu2024,Yue2026LitePT,Yilmaz2026Volt,Reichardt2026PointTransformerX}, demonstrating strong performance on 3D learning tasks.
However, point cloud Transformers often surround these simple blocks with complex processing pipelines.

Irregular spatial distributions and large point counts have motivated the use of dedicated data structures, sparse convolutions, or multistage architectures for 3D Transformers.
Although effective, these components increase implementation complexity and computational cost beyond attention itself.
Specifically, OctFormer~\cite{Wang2023} and Point Transformer V3 (PTv3)~\cite{Wu2024} organize points into serialized sequences to make local attention efficient at scene scale, while using octree-based or hash-based sparse convolutions~\cite{Wang2017,Choy2019,Graham2018} to encode local geometry.
LitePT~\cite{Yue2026LitePT} simplifies PTv3 by using sparse convolutions in the early stages and attention in the later stages.
Moreover, OctFormer, PTv3, and LitePT all retain multiscale backbones, rather than the single-scale design of standard Transformers.
Volume Transformer (Volt)~\cite{Yilmaz2026Volt} adopts a flat global-attention encoder while using a sparse convolutional teacher~\cite{Wang2017,Choy2019} to distill volumetric features into its 3D Transformer.
PointTransformerX (PTX)~\cite{Reichardt2026PointTransformerX} improves the portability and efficiency of PTv3 by removing sparse convolutions, yet it retains a hierarchical backbone and its performance remains lower than that of PTv3.
\looseness=-1

\begin{figure}[t]
  \centering
  \includegraphics[width=\columnwidth]{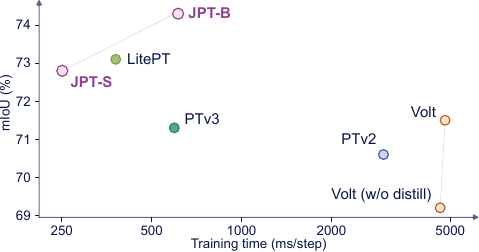}
  \caption{\textbf{Accuracy and training time on Waymo}~\cite{Sun2020Waymo}:
  Validation mIoU versus forward--backward time per step for JPT, PTv2~\cite{Wu2022}, PTv3~\cite{Wu2024}, LitePT~\cite{Yue2026LitePT}, Volt~\cite{Yilmaz2026Volt}, and Volt without its sparse-convolution teacher (w/o distill).
  All models are profiled on an NVIDIA RTX 5090 GPU using the same batch of approximately $703k$ points.
  The time axis is logarithmic.
  }
  \label{fig:waymo_time_miou}
\end{figure}

A natural question is whether we can \emph{build a point cloud Transformer from standard attention and tensor operations}, without octrees, hash tables, sparse convolutions, or a multiscale backbone, while remaining competitive with recent state-of-the-art 3D Transformers.
In this work, we take a further step toward simpler and more efficient point cloud Transformers.
Our design philosophy prioritizes simplicity and efficiency.
Thus, we build the backbone from standard attention and feed-forward layers.
Specifically, our design choices are as follows:
\begin{itemize}[leftmargin=12pt, itemsep=2pt]
  \item[-] We avoid reliance on sparse convolutional modules~\cite{Wang2023,Wu2024,Yue2026LitePT} or teachers~\cite{Yilmaz2026Volt}, and simply use axial 3D rotary positional encoding~\cite{Su2024,Heo2024} to incorporate relative geometry directly into attention.
  \item[-] We avoid a multiscale backbone~\cite{Wang2023,Wu2024,Yue2026LitePT,Reichardt2026PointTransformerX}, and simply use a flat Transformer with fixed spatial resolution and channel width.
  \item[-] We avoid multiple serialization orders~\cite{Wu2024,Yue2026LitePT} and explicit octree construction~\cite{Wang2023}, and simply use a single z-order serialization throughout.
\end{itemize}
We pursue efficiency by reducing the compute required for long point sequences.
We first apply progressive patch projections to aggregate local geometry into coarse features, then use cross-attention to construct a reduced set of tokens for Transformer processing~\cite{Jaegle2022PerceiverIO,Zhang2023a}.
We then use windowed attention~\cite{Wang2023,Yang2023Swin3D} to process the reduced tokens, with optional global attention for long-range interaction.
We reuse the same z-order serialization for patch projections and attention, both of which can be implemented with standard tensor operations without octrees or hash tables.

These design choices yield Just Point Transformers (JPT), a simpler architecture than previous models~\cite{Wang2023,Wu2024,Yue2026LitePT,Yilmaz2026Volt}.
The remaining question is whether this design can retain strong performance.
We evaluate our model on indoor and outdoor 3D understanding benchmarks, including Waymo~\cite{Sun2020Waymo}, nuScenes~\cite{Caesar2020NuScenes}, ScanNet~\cite{Dai2017a}, ScanNet200~\cite{Rozenberszki2022}, and Structured3D~\cite{Zheng2019Structured3D}.
Scaling JPT from 26.6M to 106.1M parameters consistently improves validation mIoU on all five semantic segmentation datasets, with the largest gain of 4.5 points on Structured3D~\cite{Zheng2019Structured3D}.
JPT achieves state-of-the-art segmentation performance on larger datasets with about $20k$ training samples, including Waymo, nuScenes, and Structured3D, consistently outperforming LitePT~\cite{Yue2026LitePT} and PTv3~\cite{Wu2024}.
It also remains competitive on smaller datasets with around $1k$ training samples, such as ScanNet and ScanNet200.
Despite its greater capacity, JPT has a forward--backward time per step comparable to that of PTv3 and uses less peak GPU memory (\Cref{fig:waymo_time_miou,tab:training_efficiency}).
These findings support our premise that a simple, flat point cloud Transformer can retain strong performance across diverse 3D understanding tasks.
We hope our work will inspire future research on simple and efficient point cloud Transformers.
In summary, our contributions are as follows:
\begin{itemize}[leftmargin=16pt, itemsep=2pt]
  \item[-] We introduce JPT, a simple, flat point cloud Transformer built from standard attention and tensor operations.
  \item[-] We demonstrate competitive accuracy across representative 3D understanding tasks, including semantic segmentation, instance segmentation, and object detection.
\end{itemize}

\section{Related Work} \label{sec:related}

\paragraph{3D neural networks.}
3D neural networks differ in how they represent and aggregate irregular geometry.
Early volumetric methods discretize point clouds on regular grids and apply 3D CNNs~\cite{Maturana2015,Wu2015}, incurring computation over empty space.
Point-based networks operate directly on unordered point sets through pointwise transformations or neighborhood aggregation~\cite{Qi2017a,Qi2017,Li2018,Thomas2019,Qian2022PointNeXt}.
Sparse volumetric methods organize occupied regions with octrees~\cite{Wang2017,Wang2018a,Wang2022} or hash-based grids~\cite{Graham2018,Choy2019} to avoid dense volumetric computation.
Many of these methods use specialized structures and operators for geometric aggregation and reconstruction, which may complicate integration with standard deep learning frameworks.
We use standard tensor operations and attention modules to simplify the implementation and deployment of point cloud models.
\looseness-1
\vspace{-6pt}

\paragraph{3D Transformers.}
3D Transformers balance spatial interaction against the cost of attention.
Early models use global attention~\cite{Guo2021} or attention over local neighborhoods~\cite{Zhao2021,Wu2022}.
Patch embeddings~\cite{Li2023Plain} and superpoint tokens~\cite{Robert2023SuperpointTransformer} shorten the input sequence, while PatchFormer~\cite{Cheng2022} represents global interactions through a compact set of patch bases.
Stratified Transformer~\cite{Lai2022} combines dense nearby keys with sparse distant keys, Swin3D~\cite{Yang2023Swin3D} applies shifted-window attention to sparse voxels, and Fast Point Transformer~\cite{Park2022} uses voxel hashing and continuous positional encoding.
For outdoor detection, SST~\cite{Fan2022}, SWFormer~\cite{Sun2022}, and DSVT~\cite{Wang2023DSVT} organize attention within sparse windows or sets.
FlatFormer~\cite{Liu2023FlatFormer} uses window-based sorting and grouping to balance computation.
OctFormer~\cite{Wang2023} serializes sparse point clouds in z-order to form fixed-cardinality attention windows.
PTv3~\cite{Wu2024} extends this strategy with multiple space-filling curves and efficient patch interactions, enabling larger attention groups and FlashAttention~\cite{Dao2022FlashAttention}.
LitePT~\cite{Yue2026LitePT} assigns early geometric processing to convolutional stages and later contextual processing to attention within a multiscale architecture.
Volt~\cite{Yilmaz2026Volt} uses volumetric patch tokens, a single-scale global-attention encoder, and a transposed convolution for voxel readout, with convolutional teacher distillation in its training recipe.
PTX~\cite{Reichardt2026PointTransformerX} replaces sparse convolutions and custom operators in a PTv3-style hierarchy with linear patch embedding, native pooling, and 3D rotary encoding.
Our backbone combines z-ordered serialization and windowed attention~\cite{Wang2023} with a single-scale Transformer of fixed channel width.
It avoids the multiscale hierarchy of LitePT and PTv3 and the CNN teacher and distillation used by Volt.
\looseness-1

\begin{figure*}[t]
  \centering
  \includegraphics[width=\textwidth]{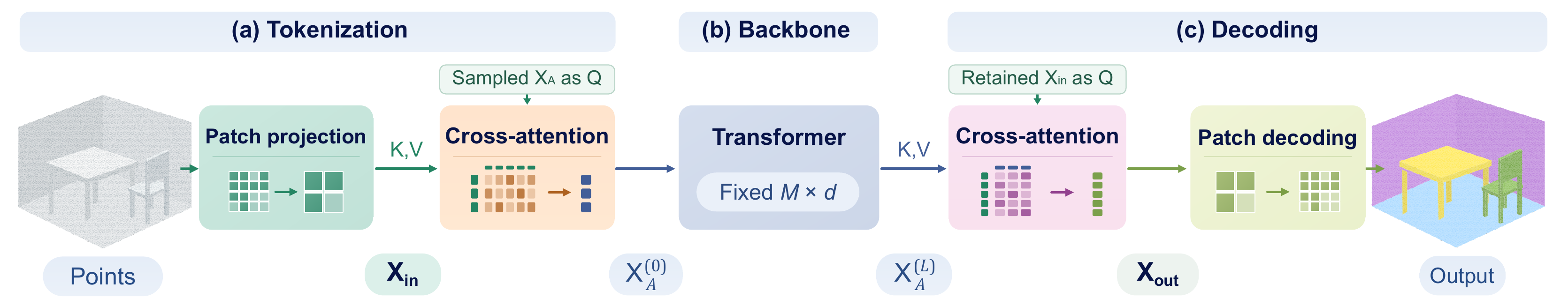}
  \caption{\textbf{Overview.}
  (a) Progressive patch projections produce complete coarse features $\mathbf{X}_{\mathrm{in}}$.
  A sampled subset queries these features through input cross-attention.
  (b) A standard Transformer processes the resulting $M$ tokens $\mathbf{X}_{\mathrm{A}}^{(0)}$ at a fixed spatial resolution and channel width $d$.
  (c) Output cross-attention uses $\mathbf{X}_{\mathrm{in}}$ as queries, with the processed tokens $\mathbf{X}_{\mathrm{A}}^{(L)}$ as keys and values, to recover features at every occupied coarse cell.
  Reverse patch projections then restore point features.
  Axial 3D RoPE is applied to queries and keys in all attention modules. \looseness=-1
  }
  \label{fig:method_overview}
\end{figure*}

\paragraph{Token reduction.}
Token reduction speeds up Transformers by shortening the sequence.
Set Transformer~\cite{Lee2019SetTransformer} uses learned inducing vectors to reduce set-attention cost.
MAE~\cite{He2022} and Point-MAE~\cite{Pang2022} encode visible patches for masked reconstruction, while PatchDropout~\cite{Liu2023PatchDropout} drops input patches during supervised training and uses the full sequence at evaluation.
Perceiver~\cite{Jaegle2021Perceiver} reads inputs into a compact learned latent array, and Perceiver IO~\cite{Jaegle2022PerceiverIO} adds query-based output decoding.
For 3D detection, VoxSeT~\cite{He2022VoxSet} uses paired cross-attention to encode variable-size voxel contents into latent codes and return features to points.
GitMerge3D~\cite{Tran2025GitMerge3D} merges and unmerges tokens around attention for dense prediction.
For shape representation and generation, 3DShape2VecSet~\cite{Zhang2023a} derives queries from subsampled input points, while LATTICE~\cite{Lai2025Lattice} anchors queries to occupied coarse-voxel centers.
We sample cross-attention queries from coarse features produced by voxel patch projections, rather than using learned latent queries~\cite{Jaegle2021Perceiver,Jaegle2022PerceiverIO} or queries derived from subsampled input points~\cite{Zhang2023a}.
This reduces Transformer computation during training while preserving complete input context within each attention group.
\looseness-1

\paragraph{Geometric positional encoding.}
Positional encoding makes attention sensitive to spatial relationships.
OctFormer~\cite{Wang2023} and PTv3~\cite{Wu2024} use sparse convolutions~\cite{Wang2017} to encode local geometric context.
RoFormer~\cite{Su2024} introduces rotary position embedding (RoPE), which encodes relative positions through query and key rotations.
RoPE has been extended to vision Transformers~\cite{Heo2024} and 3D models~\cite{Yue2026LitePT,Yilmaz2026Volt,Reichardt2026PointTransformerX,wei2025octgpt}.
We adopt axial 3D RoPE in both self-attention and cross-attention.
The patch interfaces aggregate local geometry, while RoPE supplies relative positional information throughout attention without sparse-convolutional positional layers.
\looseness-1

\section{Method} \label{sec:method}

\paragraph{Overview.} Our goal is to develop a simple and efficient 3D point Transformer that maintains strong performance without complex data structures or sparse convolutions.
An overview of the architecture is shown in \Cref{fig:method_overview}.
The architecture consists of a tokenizer, a Transformer backbone, and a decoder.
The tokenizer progressively aggregates neighboring voxels with patch projections, then uses sampled coarse features to query the complete coarse sequence through cross-attention.
The backbone processes these tokens at a fixed spatial resolution and channel width using standard Transformer blocks and axial 3D rotary positional encoding.
The decoder uses a second cross-attention block to recover features at every occupied coarse cell, then reverses the patch projections to restore features at every occupied input voxel for downstream tasks.
\looseness=-1

\subsection{Tokenization}

\begin{figure}[t]
  \centering
  \includegraphics[width=\columnwidth]{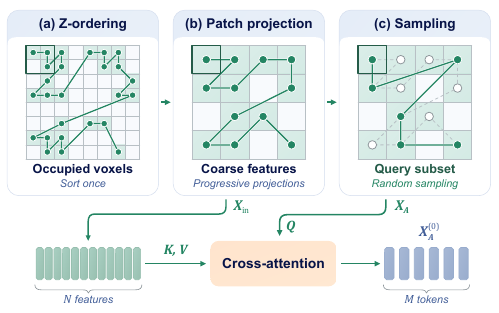}
  \caption{\textbf{From point clouds to tokens.}
  (a) Input points are voxelized, and the occupied voxels are sorted once in z-order.
  (b) Small patch projections progressively aggregate neighboring voxels into coarse features using basic tensor operations (one step shown in 2D).
  (c) Sampled coarse features supply queries to cross-attention, while the complete coarse sequence supplies keys and values.
  The resulting tokens retain the sampled positions and z-order.
  }
  \label{fig:tokenization}
\end{figure}

Tokenization converts a large, irregular point cloud into a manageable sequence of informative features for Transformer processing (\Cref{fig:tokenization}).
A natural choice is to use a single large patch projection to aggregate local geometry, as in vision Transformers~\cite{Dosovitskiy2021} and volumetric point cloud Transformers~\cite{Yilmaz2026Volt}.
However, projecting a cubic 3D patch of side length $s$ requires $s^3C_{\mathrm{in}}C_{\mathrm{out}}$ weights, where $C_{\mathrm{in}}$ and $C_{\mathrm{out}}$ are the input and output channel widths.
In sparse point clouds, many patch slots are empty, yet the projection still allocates weights to the full patch volume.
Cross-attention offers another way to construct latent tokens~\cite{Jaegle2022PerceiverIO,Zhang2023a}, but applying scene-global cross-attention directly to raw points requires each query to attend to the full point sequence.
For point clouds containing millions of points, such as those in Waymo~\cite{Sun2020Waymo}, this places a substantial computational burden on the input interface.
\looseness=-1

We therefore aggregate local geometry using a sequence of small patch projections rather than a single large patch projection.
These projections progressively form coarse features, retaining only occupied parent cells between stages.
We then use cross-attention to construct compact tokens from these features, allowing the Transformer to process a subset of occupied coarse cells during training.
This combination provides a tokenization interface that is both parameter-efficient and computationally tractable for large point clouds.
\looseness=-1

\paragraph{Progressive patch projection.}
We first map the input points $\{\mathbf{p}_i\}$ to a fine sparse grid with integer voxel coordinates $\{\mathbf{v}_i\}$ and average the features of points that share a voxel.
We sort the occupied voxels by their Morton (z-order) keys~\cite{Wang2023,Wang2017}, as shown in \Cref{fig:tokenization}-(a).
This z-order curve provides a common spatial ordering for patch projection and subsequent attention.
Voxelization and z-order sorting are performed once per input.
We store sparse voxel features in dense tensors, without hash tables~\cite{Choy2019,Wu2024} or octrees~\cite{Wang2023}.
\looseness=-1

We apply a sequence of projections with small patch sizes to progressively merge neighboring voxels.
At layer $k$, we divide the grid into non-overlapping cubic patches of side length $s_k$.
For each occupied patch, we concatenate the voxel features in a fixed spatial order, fill empty slots with zeros, and \emph{linearly project} the result to a $d$-dimensional parent feature, as shown in \Cref{fig:tokenization}-(b).
We apply normalization and GELU after each projection except the last.
For example, three projections with $s_k=2$ increase the voxel size by a factor of 8 along each axis, reaching the same coarse resolution as a single size-8 patch projection.
At each stage, we retain only occupied parents, which remain in z-order, and cache the parent and slot mappings for the decoder.

\paragraph{Latent token construction.}
Let $\mathbf{X}_{\mathrm{in}}\in\mathbb{R}^{N\times d}$ denote the complete coarse feature sequence after patch projection.
We associate each feature with its coarse voxel-center position $\mathbf{q}_i=\mathbf{v}_i+0.5$, where $\mathbf{v}_i$  denotes its integer coarse-grid coordinate.
For a specified token sampling ratio $r$ ($0 < r \le 1$), we retain each coarse feature independently with probability $r$, yielding a subset of query tokens indexed by $\mathcal{A}$, as shown in \Cref{fig:tokenization}-(c).
The retained tokens preserve z-order, and their number is $M=|\mathcal{A}|$.
Although farthest point sampling could also be used, we find independent sampling sufficient in practice and substantially more efficient.
These retained features $\mathbf{X}_{\mathcal{A}}$ query the complete sequence through a standard pre-normalized cross-attention block~\cite{Zhang2023a,Jaegle2022PerceiverIO}.
\begin{equation}
  \mathbf{X}^{(0)}_{\mathcal{A}}
  = \operatorname{CrossAttn}_{\mathrm{in}}\bigl(\mathbf{X}_{\mathcal{A}},\,\mathbf{X}_{\mathrm{in}}\bigr),
  \label{eq:backbone_context_read}
\end{equation}
where $\operatorname{CrossAttn}$ denotes the cross-attention block, with the first argument supplying queries and the second supplying keys and values.
The resulting tokens $\mathbf{X}^{(0)}_{\mathcal{A}}$ retain the sampled positions and z-order while incorporating context from the complete coarse feature sequence.
We observe that the sampling ratio $r$ controls the trade-off between training efficiency and performance.
Performance may improve as $r$ approaches $1$, at the cost of longer training time.
In practice, we can dynamically adjust the sampling ratio $r$ during training to improve efficiency.
At test time, we can retain all coarse tokens ($M=N$) for token scaling. \looseness=-1

\subsection{Transformer Backbone}

The backbone stacks $L$ pre-normalized Transformer blocks~\cite{Vaswani2017} while keeping the channel width $d$ and the $M$ token locations fixed.
Specifically, the $l$-th block updates the retained tokens $\mathbf{X}^{(l-1)}_{\mathcal{A}}$ to $\mathbf{X}^{(l)}_{\mathcal{A}}$:
\begin{equation}
  \mathbf{X}^{(l)}_{\mathcal{A}}
  = \operatorname{SelfAttn}\bigl(\mathbf{X}^{(l-1)}_{\mathcal{A}}\bigr),
  \label{eq:attention_interaction}
\end{equation}
where $\operatorname{SelfAttn}$ denotes the self-attention block.
For efficiency, we reuse the z-order established during tokenization throughout the backbone.
The z-order curve promotes spatial locality, allowing consecutive tokens to form windows for local attention~\cite{Wang2023}.
We interleave regular and shifted window attention to exchange information across window boundaries, and optionally replace a configurable number of local blocks with global self-attention blocks to connect distant regions.
The number of global blocks controls the trade-off between computation and long-range information exchange.
While PTv3~\cite{Wu2024} uses four serialization orders, our backbone uses a single z-order throughout.
Compared with Volt~\cite{Yilmaz2026Volt}, which uses global self-attention throughout, our model is about $20\times$ faster and more accurate on Waymo~\cite{Sun2020Waymo}.

\paragraph{Positional encoding.}
We use axial 3D rotary positional encoding (RoPE)~\cite{Su2024,Heo2024} to incorporate token positions into attention.
Within each head, we normalize the projected queries and keys with layer normalization, divide their channels into three sets of rotation pairs, and rotate each set according to the corresponding spatial coordinate.
3D RoPE makes attention sensitive to relative 3D displacement as token features evolve.
Prior methods encode local geometry with sparse convolutions~\cite{Wang2023,Wu2024,Yue2026LitePT} or distill features from a sparse convolutional teacher~\cite{Yilmaz2026Volt}.
Although we also observe performance improvements when using sparse convolutions, we deliberately omit them to keep the architecture simple.

\subsection{Decoder}

Dense prediction requires features at every occupied coarse cell, including those omitted by token sampling.
We therefore use a second cross-attention block with the complete coarse features $\mathbf{X}_{\mathrm{in}}$ as queries and the processed tokens $\mathbf{X}^{(L)}_{\mathcal{A}}$ as keys and values to obtain the output features $\mathbf{X}_{\mathrm{out}}$:
\begin{equation}
  \mathbf{X}_{\mathrm{out}}
  = \operatorname{CrossAttn}_{\mathrm{out}}\bigl(\mathbf{X}_{\mathrm{in}},\, \mathbf{X}^{(L)}_{\mathcal{A}}\bigr),
  \label{eq:backbone_out}
\end{equation}
where $\mathbf{X}_{\mathrm{out}}$ follows the same z-order as the input sequence.
Each query provides a path for the corresponding coarse cell's input feature, while cross-attention supplies context from the processed tokens.
A learnable token can also serve as the query, but yields slightly worse performance than directly using $\mathbf{X}_{\mathrm{in}}$, so we adopt the latter in our final design.

Starting from $\mathbf{X}_{\mathrm{out}}$, we reverse the tokenization procedure using learnable linear projections to restore features at every occupied input voxel.
The decoder uses the cached parent and slot mappings to select the occupied children at each stage.
We apply normalization and GELU after each linear projection.
At the finest level, we assign each voxel feature to all original points sharing that voxel.
A task-specific head maps the resulting point features to predictions.
\looseness=-1

\section{Results} \label{sec:result}

All our experiments use four NVIDIA 5090 GPUs, each with 32\,GB of memory.
The training, evaluation, and data augmentation settings generally follow the protocols used by LitePT~\cite{Yue2026LitePT} and Volt~\cite{Yilmaz2026Volt} for fair comparisons.
The details are provided in the supplementary material.
\looseness=-1

\paragraph{Networks.}

We use two network variants, JPT-B and JPT-S, both with $L=12$ Transformer blocks.
\begin{itemize}[leftmargin=10pt, itemsep=2pt]
  \item[-] JPT-B uses an attention width of $d=768$, 12 attention heads, and 256 output channels, with 106.1M parameters.
  \item[-] JPT-S uses an attention width of $d=384$, 6 attention heads, and 128 output channels, with 26.6M parameters.
\end{itemize}
Both variants use an MLP expansion ratio of 4, query-key normalization, axial 3D RoPE with a base of 1,000, and a maximum stochastic depth rate of 0.3.
The backbone alternates between regular and shifted window attention, while the input and output cross-attention blocks attend globally.
On Waymo~\cite{Sun2020Waymo} and for JPT-S on Structured3D, we use three successive patch projections with side lengths $(2,2,2)$, increasing the voxel size by a factor of 8 along each axis.
All other configurations use two projections with side lengths $(2,2)$, yielding a factor of 4.
The additional projection layers on Waymo increase the parameter counts of JPT-B and JPT-S by approximately 5.2M and 1.3M, respectively.

\subsection{Outdoor Semantic Segmentation}
\label{sec:outdoor_semseg}

\paragraph{Setup.}
We evaluate outdoor semantic segmentation on two LiDAR datasets, Waymo~\cite{Sun2020Waymo} and nuScenes-lidarseg~\cite{Caesar2020NuScenes}.
Waymo contains 1,150 sequences and 32,649 frames, with 23,691 frames for training and 5,976 for validation, 22 semantic classes, and approximately $175k$ points per frame.
nuScenes-lidarseg comprises 1,000 scenes and 40,157 keyframes, with 28,130 frames for training and 6,019 for validation, 16 semantic classes, and approximately $34.7k$ points per keyframe.
We use single-frame LiDAR point clouds on both datasets, with 4-dimensional input features comprising XYZ coordinates and intensity.
\looseness=-1

\begin{table}[t]
  \tablestyle{2pt}{1.1}
  \caption{\textbf{Outdoor semantic segmentation results.}}
  \label{tab:main_outdoor}
  \begin{tabular*}{\columnwidth}{@{\extracolsep{\fill}}lccccc}
    \toprule
    \multicolumn{1}{l}{\multirow{2}{*}{Method}} & \multirow{2}{*}{\#Params} & \multicolumn{2}{c}{nuScenes} & \multicolumn{2}{c}{Waymo} \\
    \cmidrule(lr){3-4}\cmidrule(lr){5-6}
    \cmidrule(lr){3-4}\cmidrule(lr){5-6}
    & & mIoU & mAcc & mIoU & mAcc \\
    \midrule
    MinkUNet~\cite{Choy2019} & 39.2M & 73.3 & -- & 65.9 & 76.6 \\
    SPVNAS~\cite{Tang2020} & 10.8M & 77.4 & -- & -- & -- \\
    Cylinder3D~\cite{Zhu2021Cylinder3D} & 26.1M & 76.1 & -- & -- & -- \\
    SphereFormer~\cite{Lai2023SphereFormer} & 32.3M & 78.4 & -- & 69.9 & -- \\
    LSK3DNet~\cite{Feng2024LSK3DNet} & 28.8M & 80.1 & -- & -- & -- \\
    PTv2~\cite{Wu2022} & 12.8M & 80.2 & -- & 70.6 & 80.2 \\
    PTv3~\cite{Wu2024} & 46.1M & 80.4 & 87.2 & 71.3 & 80.5 \\
    Volt~\cite{Yilmaz2026Volt} & 23.7M & 81.0 & -- & 71.5 & -- \\
    Volt {\scriptsize (w/o distill)} ~\cite{Yilmaz2026Volt} & 23.7M & 78.9 & 85.2 & 69.2 & 78.5 \\
    LitePT~\cite{Yue2026LitePT} & 12.7M & \underline{82.2} & \underline{88.1} & \underline{73.1} & \textbf{83.8} \\
    \midrule
    JPT-S & 26.6M & 81.8 & 87.9 & 72.8 & 82.7 \\
    JPT-B & 106.1M & \textbf{82.5} & \textbf{88.4} & \textbf{74.3} & \underline{83.2} \\
    \bottomrule
  \end{tabular*}
\end{table}

\begin{table}[t]
  \tablestyle{2pt}{1.1}
  \scriptsize
  \caption{\textbf{Training time and peak GPU memory on Waymo.}
   All models are profiled on an NVIDIA 5090 using the same batch of approximately $703k$ points.
   Time (ms/step) includes the forward and backward passes of each model.
   Memory (GiB) is the peak GPU-process memory measured by NVML, including cached memory and the CUDA context.
   The starred variants of JPT restrict cross-attention to groups of at most 4,096 tokens.
   }
  \label{tab:training_efficiency}
  \begin{tabular*}{\columnwidth}{@{\extracolsep{\fill}}lS[table-format=4.1]*{2}{S[table-format=3.1]}S[table-format=4.1]*{4}{S[table-format=3.1]}}
    \toprule
    Metric & {PTv2} & {PTv3} & {LitePT} & {Volt} & {JPT-S*} & {JPT-S} & {JPT-B*} & {JPT-B} \\
    \midrule
    Time & 2987.2 & 595.3 & 379.0 & 4803.6 & \bfseries 171.5 & 251.0 & 439.7 & 598.5 \\
    Memory & 22.9 & 30.1 & \bfseries 10.4 & 27.7 & 11.7 & 11.7 & 26.4 & 26.4 \\
    \bottomrule
  \end{tabular*}
\end{table}

\paragraph{Results.}
\Cref{tab:main_outdoor} compares our models with prior methods in terms of mean intersection-over-union (mIoU) and mean accuracy (mAcc).
Baseline results are taken from~\cite{Yue2026LitePT,Wu2024,Yilmaz2026Volt}, and we additionally train Volt~\cite{Yilmaz2026Volt} without sparse convolutional teacher distillation (w/o distill) for a direct comparison.
\emph{JPT-B achieves the highest mIoU among the compared methods on both datasets}, reaching mIoU scores of 82.5 on nuScenes-lidarseg and 74.3 on Waymo.
It surpasses the strongest baseline, LitePT~\cite{Yue2026LitePT}, by 0.3 and 1.2 mIoU points, respectively.
JPT-B also has the highest mAcc on nuScenes-lidarseg.
At a smaller model scale, JPT-S outperforms PTv3~\cite{Wu2024} by 1.4 and 1.5 mIoU points on nuScenes-lidarseg and Waymo, respectively, while using 42\% fewer parameters on nuScenes-lidarseg.
JPT-S also surpasses distilled Volt~\cite{Yilmaz2026Volt} by 0.8 and 1.3 mIoU points on the two datasets, with larger margins of 2.9 and 3.6 points over Volt without distillation.
Increasing capacity from JPT-S to JPT-B improves mIoU by 0.7 and 1.5 points on nuScenes-lidarseg and Waymo, respectively.
These results demonstrate that a flat Transformer built from standard attention and tensor operations can achieve leading outdoor segmentation accuracy without sparse convolutions or a multiscale backbone.
\looseness=-1

\paragraph{Efficiency.}
\Cref{tab:training_efficiency} compares training time and peak GPU memory on Waymo, with all models profiled in FP16 on an NVIDIA 5090 using a fixed batch of 4 samples containing approximately $703k$ points.
We use 8 activation checkpoints per model, except PTv2, which uses 16, to fit within the GPU's 32\,GB of memory.
\emph{JPT-S reduces per-step training time by 33.8\% relative to LitePT}.
Compared with Volt, it achieves a $19.1\times$ speedup while reducing peak memory by 57.8\%.
JPT-B gains 3.0 mIoU points over PTv3 at nearly comparable per-step training time (\Cref{fig:waymo_time_miou}) and uses less peak memory.
JPT-B is trained by dynamically adjusting the ratio of retained coarse tokens from 0.25 to 0.75, with a final ratio of 0.75 at the end of training.
The starred variants of JPT restrict cross-attention to groups of at most 4,096 tokens, further reducing per-step time by 31.7\% for JPT-S and 26.5\% for JPT-B.
These variants achieve mIoU scores of 72.3 and 73.2 on Waymo, respectively.
\looseness=-1

\subsection{Indoor Semantic Segmentation}

\paragraph{Setup.}
We conduct indoor semantic segmentation experiments on ScanNet~\cite{Dai2017a}, ScanNet200~\cite{Rozenberszki2022}, and Structured3D~\cite{Zheng2019Structured3D}.
ScanNet contains 1,201 training scenes and 312 validation scenes, with 20 semantic classes and approximately $145k$ points per scene.
ScanNet200 uses the same scenes and data splits but expands the label space to 200 semantic classes with a long-tailed frequency distribution.
Structured3D provides synthetic point clouds from 18,348 training rooms and 1,776 validation rooms, with 25 semantic classes and approximately $520k$ points per room.
We use normals and colors as input features, as in prior work~\cite{Wu2024,Yue2026LitePT,Yilmaz2026Volt}.
\looseness=-1

\begin{table}[t]
  \tablestyle{2pt}{1.08}
  \caption{\textbf{Indoor semantic segmentation results.}}
  \label{tab:main_indoor}
  \begin{tabular*}{\columnwidth}{@{\extracolsep{\fill}}lccccc}
    \toprule
    \multirow{2}{*}{Method} & \multirow{2}{*}{\#Params} & \multicolumn{1}{c}{ScanNet} & \multicolumn{1}{c}{ScanNet200} & \multicolumn{2}{c}{Structured3D} \\
    \cmidrule(lr){3-3}\cmidrule(lr){4-4}\cmidrule(lr){5-6}
    & & mIoU & mIoU & mIoU & mAcc \\
    \midrule
    ST~\cite{Lai2022} & 18.8M & 74.3 & -- & -- & -- \\
    PTv1~\cite{Zhao2021} & 11.4M & 70.6 & 27.8 & -- & -- \\
    PointNeXt~\cite{Qian2022PointNeXt} & 41.6M & 71.5 & -- & -- & -- \\
    MinkUNet~\cite{Choy2019} & 39.2M & 72.2 & 25.0 & 76.4 & 84.3 \\
    OctFormer~\cite{Wang2023} & 44.0M & 75.7 & 32.6 & -- & -- \\
    Swin3D~\cite{Yang2023Swin3D} & 23.6M & 76.4 & -- & -- & -- \\
    PTv2~\cite{Wu2022} & 12.8M & 75.4 & 30.2 & 79.0 & 86.8 \\
    OA-CNN~\cite{Peng2024OACNN} & 51.5M & 76.1 & 32.3 & -- & -- \\
    PTv3~\cite{Wu2024} & 46.1M & \textbf{77.5} & 35.2 & 82.4 & 90.3 \\
    PTX~\cite{Reichardt2026PointTransformerX} & 9.6M & 76.5 & -- & -- & -- \\
    Volt-S~\cite{Yilmaz2026Volt} & 23.7M & \underline{77.2} & \underline{36.2} & -- & -- \\
    LitePT~\cite{Yue2026LitePT} & 16.0M & 76.8 & 33.5  & \underline{83.6} & \underline{90.7} \\
    \midrule
    JPT-S (Ours) & 26.6M  & 75.6 & 35.4 & 82.3 &  89.7 \\
    JPT-B (Ours) & 106.1M & 76.7 & \textbf{36.3} & \textbf{86.8} & \textbf{92.1} \\
    \bottomrule
  \end{tabular*}
\end{table}

\paragraph{Results.}
\Cref{tab:main_indoor} summarizes validation results for indoor semantic segmentation, with baseline scores taken from~\cite{Wu2024,Yilmaz2026Volt,Yue2026LitePT}.
We additionally train LitePT on ScanNet200, for which its original paper did not report results.
\emph{JPT-B achieves the highest ScanNet200 validation mIoU and the best Structured3D mIoU and mAcc among the compared methods.}
On Structured3D, JPT-B exceeds LitePT~\cite{Yue2026LitePT}, the strongest baseline on this dataset, by 3.2 mIoU points and 1.4 mAcc points.
On ScanNet200 validation, JPT-B reaches 36.3 mIoU, improving over PTv3~\cite{Wu2024} by 1.1 points.
At the smaller model scale, JPT-S also outperforms PTv3 on ScanNet200 validation with 42\% fewer parameters.
These results demonstrate that a flat Transformer without sparse convolutions can achieve leading validation accuracy on ScanNet200 and Structured3D.
\looseness=-1

\begin{figure}[t]
  \centering
  \includegraphics[width=\columnwidth]{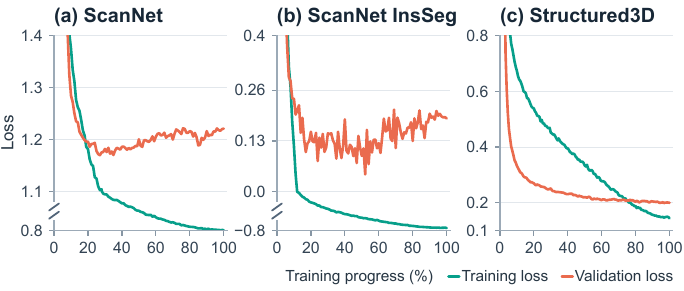}
  \caption{\textbf{Training and validation loss curves.} The panels show (a) semantic segmentation on ScanNet, (b) instance segmentation on ScanNet, and (c) semantic segmentation on Structured3D, from left to right. Training progress is normalized by the last recorded epoch of each run.
  }
  \label{fig:loss_curves}
\end{figure}

Scaling from JPT-S to JPT-B improves mIoU by 1.1 points on ScanNet, 0.9 points on ScanNet200, and 4.5 points on Structured3D.
The larger gain on Structured3D is consistent with its larger training set of 18,348 rooms, which may better support increased model capacity.
However, we observe overfitting on ScanNet, as it only contains 1,201 training scenes.
The loss curves in \Cref{fig:loss_curves} show training and validation loss on ScanNet and Structured3D.
On ScanNet, validation loss rises after an early minimum as training loss continues to decrease.
This overfitting on ScanNet may limit the benefit of increased capacity.
\looseness=-1

\subsection{Instance Segmentation}

\paragraph{Setup.}
We evaluate our method on the ScanNet~\cite{Dai2017a} instance segmentation benchmark.
Following prior work~\cite{Wu2024}, we attach a PointGroup~\cite{Jiang2020PointGroup} head to our decoder to compare backbone performance within a common instance segmentation framework.
We report mean average precision at IoU thresholds of 0.25 and 0.5 (mAP$_{25}$ and mAP$_{50}$), as well as the overall mAP.
\looseness=-1

\begin{table}[t]
  \tablestyle{1.5pt}{1.1}
  \caption{\textbf{Instance segmentation results on ScanNet.}}
  \label{tab:instance_segmentation}
  \begin{tabular*}{\columnwidth}{@{\extracolsep{\fill}}lcccc}
    \toprule
    \multirow{2}{*}{Method} & \multirow{2}{*}{\#Params} & \multicolumn{3}{c}{ScanNet} \\
    \cmidrule(lr){3-5}
    & & mAP$_{25}$ & mAP$_{50}$ & mAP \\
    \midrule
    MinkUNet~\cite{Choy2019} & 39.2M & 72.8 & 56.9 & 36.0 \\
    PTv2~\cite{Wu2022} & 12.8M & 76.3 & 60.0 & 38.3 \\
    PTv3~\cite{Wu2024} & 46.2M & 77.5 & 61.7 & \underline{40.9} \\
    LitePT~\cite{Yue2026LitePT} & 16.0M & \textbf{78.5} & \textbf{64.9} & \textbf{41.7} \\
    \midrule
    JPT-S (Ours) & 26.6M & 76.9 & \underline{62.6} & 40.1 \\
    JPT-B (Ours) & 106.1M & \underline{78.4} & 61.4 & 38.7 \\
    \bottomrule
  \end{tabular*}
  \vspace{-5pt}
\end{table}

\paragraph{Results.}

Results are summarized in \Cref{tab:instance_segmentation}, with baseline scores taken from~\cite{Wu2024,Yue2026LitePT}.
\emph{JPT-S achieves the second-highest mAP$_{50}$ among the compared methods}, exceeding PTv3~\cite{Wu2024} by 0.9 points with 42\% fewer parameters.
JPT-B achieves the second-highest mAP$_{25}$ of 78.4\%, just 0.1 point below LitePT~\cite{Yue2026LitePT}.
These results show that our flat Transformer backbone also delivers competitive instance segmentation performance with a standard PointGroup head.

Scaling from JPT-S to JPT-B improves mAP$_{25}$ by 1.5 points, but reduces mAP$_{50}$ and overall mAP by 1.2 and 1.4 points, respectively.
The instance segmentation curves in \Cref{fig:loss_curves} likewise show that validation loss increases in the later stages of training while training loss continues to decrease, indicating overfitting that may contribute to the weaker scaling on ScanNet.

\subsection{Object Detection}

\paragraph{Setup.}
We evaluate 3D object detection on the Waymo Open Dataset~\cite{Sun2020Waymo} using single-frame inputs.
It covers urban and suburban driving scenes and provides oriented 3D bounding-box annotations.
Following FlatFormer~\cite{Liu2023FlatFormer}, PTv3~\cite{Wu2024}, and LitePT~\cite{Yue2026LitePT}, we adopt the CenterPoint-Pillar detection framework~\cite{Yin2021CenterPoint}.
We compare against detectors with anchor-based~\cite{Lang2019PointPillars} and center-based~\cite{Yin2021CenterPoint} heads.
We report results for vehicles, pedestrians, and cyclists using the official L2 mean average precision (mAP) and its heading-weighted variant (APH).
The overall mAPH is the equal-weight mean of the three class-specific APH scores.
\vspace{-6pt}

\begin{table}[t]
  \tablestyle{3pt}{1.1}
  \caption{\textbf{Object detection on Waymo with single-frame inputs.}
  LitePT* denotes our reproduction with a reduced total batch size (16 vs.\ 64) on fewer GPUs (4 vs.\ 16). JPT uses the same training configuration as LitePT* for a fair comparison.
  }
  \label{tab:waymo_detection}
  \begin{tabular*}{\columnwidth}{@{\extracolsep{\fill}}lccccccc}
    \toprule
    & \multicolumn{2}{c}{Vehicle L2} & \multicolumn{2}{c}{Pedestrian L2} & \multicolumn{2}{c}{Cyclist L2} & Mean L2 \\
    \cmidrule(lr){2-3}\cmidrule(lr){4-5}\cmidrule(lr){6-7}\cmidrule(lr){8-8}
    Method & mAP & APH & mAP & APH & mAP & APH & mAPH \\
    \midrule
    PointPillars~\cite{Lang2019PointPillars} & 63.6 & 63.1 & 62.8 & 50.3 & 61.9 & 59.9 & 57.8 \\
    CenterPoint~\cite{Yin2021CenterPoint} & 66.7 & 66.2 & 68.3 & 62.6 & 68.7 & 67.6 & 65.5 \\
    SST~\cite{Fan2022} & 64.8 & 64.4 & 71.7 & 63.0 & 68.0 & 66.9 & 64.8 \\
    SST-Center~\cite{Fan2022} & 66.6 & 66.2 & 72.4 & 65.0 & 68.9 & 67.6 & 66.3 \\
    VoxSet~\cite{He2022VoxSet} & 66.0 & 65.6 & 72.5 & 65.4 & 69.0 & 67.7 & 66.2 \\
    PillarNet~\cite{Shi2022PillarNet} & 70.4 & 69.9 & 71.6 & 64.9 & 67.8 & 66.7 & 67.2 \\
    FlatFormer~\cite{Liu2023FlatFormer} & 69.0 & 68.6 & 71.5 & 65.3 & 68.6 & 67.5 & 67.2 \\
    PTv3~\cite{Wu2024} & \underline{71.2} & \underline{70.8} & \textbf{76.3} & \textbf{70.4} & \underline{71.5} & \underline{70.4} & \underline{70.5} \\
    LitePT~\cite{Yue2026LitePT}  & \textbf{71.6} & \textbf{71.2} & \underline{76.1} & \underline{70.1} & \textbf{71.8} & \textbf{70.7} & \textbf{70.7} \\
    \midrule
    LitePT*~\cite{Yue2026LitePT}  & 70.3 & 69.9 & 75.9 & 69.7 & 71.4 & 70.2 & 69.9 \\
    JPT (Ours) & 70.4 & 70.1 & 74.6 & 68.6 & 70.1 & 69.1 & 69.3 \\
    \bottomrule
  \end{tabular*}
\end{table}

\paragraph{Results.}

\Cref{tab:waymo_detection} summarizes the results, with baseline scores from~\cite{Wu2024,Yue2026LitePT}.
For comparison under our available training resources, we reproduce LitePT with a total batch size of 16 on 4 GPUs (denoted LitePT*), compared with a batch size of 64 on 16 GPUs in the original work~\cite{Yue2026LitePT}.
The smaller batch size may contribute to its slightly lower performance.
Note that PTv3~\cite{Wu2024} and LitePT~\cite{Yue2026LitePT} use single-stage backbones without spatial downsampling to retain spatial detail for detection, whereas they use multistage backbones for segmentation.
JPT uses the same flat backbone design, with fixed spatial resolution and channel width, for both segmentation and detection.
\emph{JPT achieves 69.3\% L2 mAPH, exceeding CenterPoint and FlatFormer by 3.8 and 2.1 points, respectively.}
Under the same local training configuration, JPT is 0.6 mAPH points below LitePT* and achieves a higher Vehicle APH of 70.1\% versus 69.9\%.
These results extend the applicability of our flat Transformer backbone from segmentation to single-frame 3D detection without introducing sparse convolutions into the backbone.
\looseness=-1

\section{Ablations and Analysis} \label{sec:ablation}

We conduct ablation studies on single-frame semantic segmentation using Waymo.
Waymo provides approximately 20 times as many training samples as ScanNet, which may reduce the risk of overfitting and help isolate the effects of architectural choices.
Unless otherwise specified, we hold all other training and evaluation settings fixed within each ablation.
We train for 50 epochs in the ablations, instead of 80 epochs as in the main Waymo experiments (\cref{sec:outdoor_semseg}).

\paragraph{Training token retention.}
We first vary the number of tokens retained during training to assess the trade-off between segmentation accuracy and computational cost.
A representative batch of 4 Waymo samples contains approximately $702k$ input points and $120k$ coarse features after voxelization and patch projection.
We profile JPT-B on a single NVIDIA 5090 GPU using FP16 and 8 gradient checkpoints.
\Cref{tab:token_number} reports mIoU, memory usage, and forward--backward time per batch.
With a token retention ratio of $0.75$, the model achieves 73.3 mIoU versus 73.2 with the full training sequence, while reducing training time by 23.8\% and memory usage by 14.6\%.
At a token retention ratio of $0.5$, time and memory decrease by 46.9\% and 28.4\%, respectively, with a 1.0-point mIoU drop.
These results support using a reduced backbone sequence during training to balance segmentation accuracy and computational cost.

\begin{table}[t]
  \tablestyle{4pt}{1.08}
  \caption{\textbf{Effect of training token retention on Waymo.} Time covers the forward and backward passes of JPT-B with a batch of 4 samples containing approximately 705k input points on a single NVIDIA 5090 GPU. Memory is the peak usage.}
  \label{tab:token_number}
  \begin{tabular*}{\columnwidth}{@{\extracolsep{\fill}}lcccc}
    \toprule
    Ratio & {0.25} & {0.5} & {0.75} & {1.0} \\
    \midrule
    mIoU (w/ token scaling) & 70.5 & 72.2 & 73.3 & 73.2   \\
    mIoU (w/o token scaling) & 70.2 & 72.0 & 73.1 & 73.2    \\
    Memory (GB) & 17.8 & 22.2 & 26.4 & 30.95          \\
    Time (ms) & 344.5 & 588.9 & 845.6 & 1109.4        \\
    \bottomrule
  \end{tabular*}
\end{table}

\paragraph{Test-time token scaling.}
Although JPT is trained with a reduced token sequence, it can process the complete sequence at test time without retraining.
\Cref{tab:token_number} compares evaluation with and without test-time token scaling.
Test-time scaling consistently improves mIoU by 0.2 to 0.3 points across the reduced training retention ratios.
When trained with a token retention ratio of $0.75$ and evaluated with all tokens, JPT achieves 73.3 mIoU, slightly higher than the 73.2 achieved with full-token training.
We hypothesize that the reduced training sequence acts as a form of regularization, improving generalization to the complete coarse sequence at test time.
\looseness=-1

\paragraph{Choice of query tokens.}
The output cross-attention uses the complete coarse features $\mathbf{X}_{\mathrm{in}}$ as queries, as depicted in \Cref{fig:method_overview}.
To assess the contribution of query content, we replace these features with a shared learnable vector repeated at every occupied coarse cell, keeping the RoPE coordinates and other network components fixed.
With JPT-S on Waymo, this variant achieves 71.3 mIoU, a 0.6-point drop from the original design (71.9).
This result supports retaining input-dependent query features for dense reconstruction.
\vspace{-5pt}

\paragraph{Progressive projection.}
We compare progressive projections using small patches with a single large projection for coarse feature construction.
For JPT-B on Waymo, three $2\times2\times2$ projections downsample the grid eightfold per axis.
Including reverse projections, the encoder and decoder interfaces use approximately 12.1M parameters with progressive projections, versus 102.2M with a single $8\times8\times8$ projection at the same channel widths.
The single-projection decoder dominates the parameter count, mapping 768 channels linearly to 512 voxel slots with 256 channels each.
We also observe fewer gradient explosions and loss spikes with progressive projections.
\looseness=-1

\paragraph{Full attention in the backbone.}
In JPT, both cross-attention modules already operate globally, and the backbone uses local windowed attention for efficiency.
We replace 2 to 4 local attention layers in the backbone with full attention.
Increasing the number of full-attention layers consistently reduces training loss, but yields little improvement in validation mIoU.
On a single NVIDIA 5090 GPU with a batch size of 4, each additional full-attention layer increases the per-batch training time of JPT-S by 27\,ms, approximately 11\% relative to the JPT-S baseline in \Cref{tab:training_efficiency}.

\paragraph{Relation to Perceiver and VecSet.}
Perceiver~\cite{Jaegle2022PerceiverIO,Jaegle2021Perceiver} and VecSet~\cite{Zhang2023a} use a small set of learned latent vectors to encode large input sequences and decode the resulting representations through cross-attention.
In contrast, JPT first projects point features into a coarse sequence before cross-attention, reducing the sequence lengths processed by its input and output interfaces.
JPT's latent queries are sampled coarse features, and the resulting tokens retain their 3D coordinates, allowing RoPE to encode relative spatial relationships.
We construct a Perceiver-style baseline~\cite{Jaegle2022PerceiverIO} that reads raw point features into learned latents and predicts labels through coordinate-conditioned point queries.
With other training settings and architectural choices fixed, this baseline achieves 67.4 mIoU on Waymo, \emph{4.5 points below JPT-S}.
Its measured training step time is 688.6\,ms, approximately \emph{$2.7\times$ that of JPT-S}.
The baseline's cross-attention layers process the full input sequence and account for approximately 80\% (549.7\,ms) of the total step time.
\looseness=-1

\section{Conclusion} \label{sec:conclusion}

We presented Just Point Transformers (JPT), a simple point cloud architecture built from standard attention and tensor operations.
We aggregate local geometry with progressive patch projections and use cross-attention to reduce the number of tokens processed by the Transformer.
Evaluation on representative indoor and outdoor benchmarks demonstrates that JPT achieves competitive performance across semantic segmentation, instance segmentation, and object detection.

A limitation of JPT is that it is prone to overfitting on smaller datasets such as ScanNet.
Convolutional locality and hierarchical multiscale processing may provide useful inductive biases when training data are limited.
Our results on larger datasets suggest that these architectural components are not essential for strong segmentation performance when sufficient training data are available.
This motivates further exploration of large-scale training with larger models and more diverse point cloud data.
Unsupervised pretraining on large collections of unlabeled point clouds is another promising direction for improving data efficiency and generalization to smaller downstream datasets.

\clearpage

\section*{LLM Usage Statement}
We developed the ideas, made the design choices, and obtained all reported measurements experimentally.
OpenAI Codex assisted with code and presentation; we reviewed the AI-assisted material and take full responsibility for this work.
\looseness=-1

\clearpage
\appendix
\section*{Appendix} \label{sec:appendix}

In this appendix, we provide details about our implementation and the training settings used in our experiments.

\section{Network Details}

\Cref{tab:waymo_architecture} lists the settings for JPT-S and JPT-B.
Both models use patch projections, an input cross-attention block, 12 self-attention blocks, an output cross-attention block, and reverse patch projections.
\looseness=-1

\begin{table}[ht]
  \tablestyle{4pt}{1.1}
  \caption{\textbf{Network configurations.} Both cross-attention blocks attend globally over the full token sequence, with entries shown as queries $\leftarrow$ keys and values.}
  \label{tab:waymo_architecture}
  \begin{tabular*}{\columnwidth}{@{\extracolsep{\fill}}lcc@{}}
    \toprule
    Setting & JPT-S & JPT-B \\
    \midrule
    Voxelization & \multicolumn{2}{l}{2\,cm (indoor), 5\,cm (outdoor)} \\
    Sorting & \multicolumn{2}{l}{Morton order (z-order)} \\
    Patch projection & \multicolumn{2}{l}{2 or 3 linear projections on $2\times2\times2$ patches} \\
    Input cross-attention & \multicolumn{2}{l}{Retained cells $\leftarrow$ all coarse cells} \\
    Backbone width & 384 & 768 \\
    Attention heads & 6 & 12 \\
    MLP hidden width & 1,536 & 3,072 \\
    Decoder output width & 128 & 256 \\
    Window size & 1024 & 1024  \\
    Output cross-attention & \multicolumn{2}{l}{All coarse cells $\leftarrow$ backbone tokens} \\
    Inverse projection & \multicolumn{2}{l}{2 or 3 linear projections on $2\times2\times2$ patches} \\
    \bottomrule
  \end{tabular*}
\end{table}

We use a voxel spacing of 2\,cm for indoor scenes and 5\,cm for outdoor scenes.
Each projection groups $2\times2\times2$ child cells into one parent.
For Waymo, we use 3 projections to reduce the resolution by a factor of 8. For all other datasets, we use 2 projections to reduce it by a factor of 4.
Batch normalization and GELU follow each intermediate linear projection.
The final projection produces the complete coarse sequence.
\looseness=-1

During training, we retain each coarse cell independently with probability $r$ (e.g., 0.75 or 0.5).
To reduce training cost, we can start with a lower retention probability and gradually increase $r$ to its target value.
The 12 attention blocks preserve token positions and feature dimensions.
Each block applies self-attention followed by a GELU MLP, with pre-normalization and a residual connection for each sublayer.
The stochastic depth rate increases linearly from 0 to 0.3 across the 12 blocks.

\section{Implementation Details}

Our training settings broadly follow PTv3~\cite{Wu2024} and LitePT~\cite{Yue2026LitePT}.
We train all models in PyTorch on 4 NVIDIA RTX 5090 GPUs with a cosine one-cycle learning rate schedule.
For segmentation, we use the AdamW optimizer and the cross-entropy and multiclass Lov\'asz losses.
We maintain an exponential moving average of the model weights with a decay of 0.999.
\looseness=-1

\paragraph{Waymo.}
We train for 80 epochs in batches of 12 LiDAR scans.
\emph{Training takes 19 hours for JPT-S and 37 hours for JPT-B.}
Learning rates peak at $2\times10^{-4}$ for the 12 Transformer blocks and $2\times10^{-3}$ for all other parameters, then decay to 0.1\% of their respective peaks.
Weight decay is 0.005 for JPT-S and 0.01 for JPT-B.
Both models use a target retention probability of 0.75.
To speed up training, we start with a retention probability of 0.25 and increase it gradually to 0.75; thus the early training steps use fewer coarse tokens and require less memory.

The input features are the 3D coordinates and intensity.
For data augmentation, we rotate each scan about the vertical axis by an angle drawn uniformly from $[-\pi,\pi]$ with probability 0.5.
We scale each scan by a factor drawn uniformly from $[0.9,1.1]$ and flip it along the $x$ and $y$ axes independently, with probability 0.5 per axis.
Before voxelization, we add Gaussian noise to each coordinate (standard deviation 5\,mm, clipped to $\pm2$\,cm).
We sample one point per occupied 5\,cm voxel and mix scans in pairs with probability 0.8 per batch.
\looseness=-1

\paragraph{nuScenes.}
We train for 80 epochs in batches of 12 LiDAR scans with weight decay 0.01. \emph{Training takes about 7 hours for JPT-S and 11 hours for JPT-B.}
Learning rates reach the same peaks as on Waymo after 4\% of the training steps and end at 1\% of those peaks.

Each input is a single LiDAR keyframe. Point features consist of the 3D coordinates and the return intensity, which we divide by 255.
We use the same geometric augmentations, 5\,cm voxel sampling, and pairwise scan mixing as on Waymo.
After two patch projections, we retain each coarse token with probability 0.75 during training.
\looseness=-1

\paragraph{Structured3D.}
We train for 300 epochs in batches of 48 room crops with weight decay 0.05. \emph{Training takes about 30 hours for JPT-S and 46 hours for JPT-B.}
After 5\% of the training steps, learning rates peak at $6\times10^{-4}$ for the Transformer blocks and $6\times10^{-3}$ for all other parameters. Both end at 1\% of their peaks.
We clip the gradient norm to 1.
Both models use two patch projections and retain coarse tokens with probability 0.75.

We use each point's RGB values and surface normal as input features.
We crop each room to at most 300,000 points. With probability 0.2, we randomly drop 20\% of the remaining points.
We use the same vertical-axis rotation, scaling, flips, and coordinate jitter as on Waymo. We also rotate about each horizontal axis independently with probability 0.5, drawing each angle uniformly from $[-\pi/64,\pi/64]$.
We sample one point per occupied 2\,cm voxel and take a random spatial crop containing 80\% of the sampled points. If the crop exceeds 102,400 points, we crop it again to meet this limit.
We apply random contrast adjustments, color shifts, and color jitter before scaling RGB values to $[0,1]$. We mix room crops in pairs with probability 0.8 per batch.
\looseness=-1

\paragraph{ScanNet and ScanNet200.}
We train for 800 epochs on ScanNet (20 classes) and ScanNet200 (200 classes), with a batch size of 16 and weight decay 0.05.
\emph{On ScanNet, training takes about 11 hours for JPT-S and 16 hours for JPT-B.}
All parameters use the same learning rate, which peaks at $10^{-3}$ after 5\% of the training steps and ends at 1\% of its peak. We apply label smoothing of 0.1 to the cross-entropy term.

The input features are RGB values and surface normals. We use the same point dropout, scene rotations, scaling, flips, coordinate jitter, and color augmentations as on Structured3D, plus two-scale elastic distortion with probability 0.95.
Object augmentations include random translations of up to 10\,cm per axis, rotations of up to $\pi/4$ about the vertical axis, horizontal flips, and scaling by a factor drawn from $[0.9,1.1]$.
For each object, we zero its RGB values with probability 0.2 and mask half its point labels with probability 0.1. We pair objects at random and swap their positions with probability 0.2 per pair.
We sample one point per occupied 2\,cm voxel. We then crop around a random point, drawing the fraction of points to retain uniformly from $[0.6,1]$. We mix scene crops in pairs with probability 0.85 per batch.

\paragraph{ScanNet Instance Segmentation.}
We attach a PointGroup~\cite{Jiang2020PointGroup} head to each decoder. For each point, the head predicts a semantic class and a 3D offset to the instance centroid. We sum the cross-entropy and multiclass Lov\'asz losses for the 20 semantic classes.
We train for 800 epochs with a batch size of 12 and weight decay 0.05. \emph{Training takes about 10 hours for JPT-S and 15 hours for JPT-B.}
After 5\% of the training steps, learning rates peak at $6\times10^{-4}$ for the 12 Transformer blocks and $6\times10^{-3}$ for all other parameters. Both end at 0.01\% of their peaks.
Both models use two patch projections and retain coarse tokens with probability 0.75 during training. JPT-B projects the coarse features to 256 channels before upsampling.

We use RGB and surface normals as input features, with the same scene rotations, scaling, flips, coordinate jitter, and elastic distortion as for ScanNet semantic segmentation.
With probability 0.5, we drop 20\% of the points. Color augmentations include random contrast adjustment, shifts of up to 10\% of the channel range, and color jitter.
We sample one point per occupied 2\,cm voxel and take a random spatial crop containing 80\% of the sampled points. We mix scene crops in pairs with probability 0.8 per batch.

\paragraph{Waymo Object Detection.}
We train for 40 epochs with Adam, a batch size of 16, and decoupled weight decay of 0.01. \emph{Training takes about 70 hours.}
The learning rate starts at $6\times10^{-4}$, peaks at $6\times10^{-3}$ after 40\% of the training steps, and decays to $6\times10^{-8}$. We clip the gradient norm to 10.
\looseness=-1

Each point contributes its 3D coordinates, return intensity, and return elongation.
During training, we sample objects from a ground-truth database. The targets of 15 vehicles, 10 pedestrians, and 10 cyclists per scene include objects already in the scene.
We randomly flip scenes along the two horizontal axes. We draw vertical-axis rotation angles uniformly from $[-\pi/4,\pi/4]$ and scale factors uniformly from $[0.95,1.05]$.
At inference, we threshold heatmap scores at 0.1 and combine the remaining scores with predicted IoUs. We apply class-wise non-maximum suppression with IoU thresholds of 0.75 for vehicles, 0.60 for pedestrians, and 0.55 for cyclists.
\looseness=-1


{\small
  \begin{thebibliography}{60}
\providecommand{\natexlab}[1]{#1}
\providecommand{\url}[1]{\texttt{#1}}
\expandafter\ifx\csname urlstyle\endcsname\relax
  \providecommand{\doi}[1]{doi: #1}\else
  \providecommand{\doi}{doi: \begingroup \urlstyle{rm}\Url}\fi

\bibitem[Caesar et~al.(2020)Caesar, Bankiti, Lang, Vora, Liong, Xu, Krishnan, Pan, Baldan, and Beijbom]{Caesar2020NuScenes}
Holger Caesar, Varun Bankiti, Alex~H. Lang, Sourabh Vora, Venice~Erin Liong, Qiang Xu, Anush Krishnan, Yu Pan, Giancarlo Baldan, and Oscar Beijbom.
\newblock {nuScenes}: A multimodal dataset for autonomous driving.
\newblock In \emph{CVPR}, 2020.

\bibitem[Cheng et~al.(2021)Cheng, Wan, Shen, and Wu]{Cheng2022}
Zhang Cheng, Haocheng Wan, Xinyi Shen, and Zizhao Wu.
\newblock {PatchFormer}: A versatile {3D} transformer based on patch attention.
\newblock In \emph{CVPR}, 2021.

\bibitem[Choy et~al.(2019)Choy, Gwak, and Savarese]{Choy2019}
Christopher Choy, JunYoung Gwak, and Silvio Savarese.
\newblock {4D} spatio-temporal convnets: {Minkowski} convolutional neural networks.
\newblock In \emph{CVPR}, 2019.

\bibitem[Dai et~al.(2017)Dai, Chang, Savva, Halber, Funkhouser, and Nie{\ss}ner]{Dai2017a}
Angela Dai, Angel~X. Chang, Manolis Savva, Maciej Halber, Thomas Funkhouser, and Matthias Nie{\ss}ner.
\newblock {ScanNet}: Richly-annotated {3D} reconstructions of indoor scenes.
\newblock In \emph{CVPR}, 2017.

\bibitem[Dao et~al.(2022)Dao, Fu, Ermon, Rudra, and R{\'e}]{Dao2022FlashAttention}
Tri Dao, Daniel~Y. Fu, Stefano Ermon, Atri Rudra, and Christopher R{\'e}.
\newblock {FlashAttention}: Fast and memory-efficient exact attention with {IO}-awareness.
\newblock In \emph{NeurIPS}, 2022.

\bibitem[Dosovitskiy et~al.(2021)Dosovitskiy, Beyer, Kolesnikov, Weissenborn, Zhai, Unterthiner, Dehghani, Minderer, Heigold, Gelly, et~al.]{Dosovitskiy2021}
Alexey Dosovitskiy, Lucas Beyer, Alexander Kolesnikov, Dirk Weissenborn, Xiaohua Zhai, Thomas Unterthiner, Mostafa Dehghani, Matthias Minderer, Georg Heigold, Sylvain Gelly, et~al.
\newblock An image is worth 16x16 words: Transformers for image recognition at scale.
\newblock In \emph{ICLR}, 2021.

\bibitem[Fan et~al.(2022)Fan, Pang, Zhang, Wang, Zhao, Wang, Wang, and Zhang]{Fan2022}
Lue Fan, Ziqi Pang, Tianyuan Zhang, Yu-Xiong Wang, Hang Zhao, Feng Wang, Naiyan Wang, and Zhaoxiang Zhang.
\newblock Embracing single stride {3D} object detector with sparse transformer.
\newblock In \emph{CVPR}, 2022.

\bibitem[Feng et~al.(2024)Feng, Wang, Ma, and Yang]{Feng2024LSK3DNet}
Tuo Feng, Wenguan Wang, Fan Ma, and Yi Yang.
\newblock {LSK3DNet}: Towards effective and efficient {3D} perception with large sparse kernels.
\newblock In \emph{CVPR}, 2024.

\bibitem[Graham et~al.(2018)Graham, Engelcke, and van~der Maaten]{Graham2018}
Benjamin Graham, Martin Engelcke, and Laurens van~der Maaten.
\newblock {3D} semantic segmentation with submanifold sparse convolutional networks.
\newblock In \emph{CVPR}, 2018.

\bibitem[Guo et~al.(2021)Guo, Cai, Liu, Mu, Martin, and Hu]{Guo2021}
Meng-Hao Guo, Jun-Xiong Cai, Zheng-Ning Liu, Tai-Jiang Mu, Ralph~R Martin, and Shi-Min Hu.
\newblock {PCT}: Point cloud transformer.
\newblock \emph{Comput. Vis. Media}, 7\penalty0 (2), 2021.

\bibitem[He et~al.(2022{\natexlab{a}})He, Li, Li, and Zhang]{He2022VoxSet}
Chenhang He, Ruihuang Li, Shuai Li, and Lei Zhang.
\newblock Voxel set transformer: A set-to-set approach to {3D} object detection from point clouds.
\newblock In \emph{CVPR}, 2022{\natexlab{a}}.

\bibitem[He et~al.(2022{\natexlab{b}})He, Chen, Xie, Li, Doll{\'a}r, and Girshick]{He2022}
Kaiming He, Xinlei Chen, Saining Xie, Yanghao Li, Piotr Doll{\'a}r, and Ross Girshick.
\newblock Masked autoencoders are scalable vision learners.
\newblock In \emph{CVPR}, 2022{\natexlab{b}}.

\bibitem[Heo et~al.(2024)Heo, Park, Han, and Yun]{Heo2024}
Byeongho Heo, Song Park, Dongyoon Han, and Sangdoo Yun.
\newblock Rotary position embedding for vision transformer.
\newblock In \emph{ECCV}, 2024.

\bibitem[Jaegle et~al.(2021)Jaegle, Gimeno, Brock, Vinyals, Zisserman, and Carreira]{Jaegle2021Perceiver}
Andrew Jaegle, Felix Gimeno, Andy Brock, Oriol Vinyals, Andrew Zisserman, and Joao Carreira.
\newblock Perceiver: General perception with iterative attention.
\newblock In \emph{ICML}, 2021.

\bibitem[Jaegle et~al.(2022)Jaegle, Borgeaud, Alayrac, Doersch, Ionescu, Ding, Koppula, Zoran, Brock, Shelhamer, H{\'e}naff, Botvinick, Zisserman, Vinyals, and Carreira]{Jaegle2022PerceiverIO}
Andrew Jaegle, Sebastian Borgeaud, Jean-Baptiste Alayrac, Carl Doersch, Catalin Ionescu, David Ding, Skanda Koppula, Daniel Zoran, Andrew Brock, Evan Shelhamer, Olivier H{\'e}naff, Matthew~M. Botvinick, Andrew Zisserman, Oriol Vinyals, and Jo{\~a}o Carreira.
\newblock Perceiver {IO}: A general architecture for structured inputs \& outputs.
\newblock In \emph{ICLR}, 2022.

\bibitem[Jiang et~al.(2020)Jiang, Zhao, Shi, Liu, Fu, and Jia]{Jiang2020PointGroup}
Li Jiang, Hengshuang Zhao, Shaoshuai Shi, Shu Liu, Chi-Wing Fu, and Jiaya Jia.
\newblock {PointGroup}: Dual-set point grouping for {3D} instance segmentation.
\newblock In \emph{CVPR}, 2020.

\bibitem[Lai et~al.(2022)Lai, Liu, Jiang, Wang, Zhao, Liu, Qi, and Jia]{Lai2022}
Xin Lai, Jianhui Liu, Li Jiang, Liwei Wang, Hengshuang Zhao, Shu Liu, Xiaojuan Qi, and Jiaya Jia.
\newblock Stratified transformer for {3D} point cloud segmentation.
\newblock In \emph{CVPR}, 2022.

\bibitem[Lai et~al.(2023)Lai, Chen, Lu, Liu, and Jia]{Lai2023SphereFormer}
Xin Lai, Yukang Chen, Fanbin Lu, Jianhui Liu, and Jiaya Jia.
\newblock Spherical transformer for {LiDAR}-based {3D} recognition.
\newblock In \emph{CVPR}, 2023.

\bibitem[Lai et~al.(2026)Lai, Zhao, Zhao, Liu, Lin, Huang, Guo, and Yue]{Lai2025Lattice}
Zeqiang Lai, Yunfei Zhao, Zibo Zhao, Haolin Liu, Qingxiang Lin, Jingwei Huang, Chunchao Guo, and Xiangyu Yue.
\newblock {LATTICE}: Democratize high-fidelity {3D} generation at scale.
\newblock In \emph{CVPR}, 2026.

\bibitem[Lang et~al.(2019)Lang, Vora, Caesar, Zhou, Yang, and Beijbom]{Lang2019PointPillars}
Alex~H. Lang, Sourabh Vora, Holger Caesar, Lubing Zhou, Jiong Yang, and Oscar Beijbom.
\newblock {PointPillars}: Fast encoders for object detection from point clouds.
\newblock In \emph{CVPR}, 2019.

\bibitem[Lee et~al.(2019)Lee, Lee, Kim, Kosiorek, Choi, and Teh]{Lee2019SetTransformer}
Juho Lee, Yoonho Lee, Jungtaek Kim, Adam Kosiorek, Seungjin Choi, and Yee~Whye Teh.
\newblock Set transformer: A framework for attention-based permutation-invariant neural networks.
\newblock In \emph{ICML}, 2019.

\bibitem[Li and Heizmann(2023)]{Li2023Plain}
Lanxiao Li and Michael Heizmann.
\newblock Applying plain transformers to real-world point clouds.
\newblock \emph{arXiv preprint arXiv:2303.00086}, 2023.

\bibitem[Li et~al.(2018)Li, Bu, Sun, Wu, Di, and Chen]{Li2018}
Yangyan Li, Rui Bu, Mingchao Sun, Wei Wu, Xinhan Di, and Baoquan Chen.
\newblock {PointCNN}: Convolution on x-transformed points.
\newblock In \emph{NeurIPS}, 2018.

\bibitem[Liu et~al.(2023{\natexlab{a}})Liu, Matsoukas, Strand, Azizpour, and Smith]{Liu2023PatchDropout}
Yue Liu, Christos Matsoukas, Fredrik Strand, Hossein Azizpour, and Kevin Smith.
\newblock {PatchDropout}: Economizing vision transformers using patch dropout.
\newblock In \emph{WACV}, 2023{\natexlab{a}}.

\bibitem[Liu et~al.(2023{\natexlab{b}})Liu, Yang, Tang, Yang, and Han]{Liu2023FlatFormer}
Zhijian Liu, Xinyu Yang, Haotian Tang, Shang Yang, and Song Han.
\newblock {FlatFormer}: Flattened window attention for efficient point cloud transformer.
\newblock In \emph{CVPR}, 2023{\natexlab{b}}.

\bibitem[Maturana and Scherer(2015)]{Maturana2015}
Daniel Maturana and Sebastian Scherer.
\newblock {VoxNet}: A {3D} convolutional neural network for real-time object recognition.
\newblock In \emph{IROS}, 2015.

\bibitem[Pang et~al.(2022)Pang, Wang, Tay, Liu, Tian, and Yuan]{Pang2022}
Yatian Pang, Wenxiao Wang, Francis~EH Tay, Wei Liu, Yonghong Tian, and Li Yuan.
\newblock Masked autoencoders for point cloud self-supervised learning.
\newblock In \emph{ECCV}, 2022.

\bibitem[Park et~al.(2022)Park, Jeong, Cho, and Park]{Park2022}
Chunghyun Park, Yoonwoo Jeong, Minsu Cho, and Jaesik Park.
\newblock Fast point transformer.
\newblock In \emph{CVPR}, 2022.

\bibitem[Peng et~al.(2024)Peng, Wu, Jiang, Chen, Zhao, Tian, and Jia]{Peng2024OACNN}
Bohao Peng, Xiaoyang Wu, Li Jiang, Yukang Chen, Hengshuang Zhao, Zhuotao Tian, and Jiaya Jia.
\newblock {OA-CNNs}: Omni-adaptive sparse {CNNs} for {3D} semantic segmentation.
\newblock In \emph{CVPR}, 2024.

\bibitem[Qi et~al.(2017{\natexlab{a}})Qi, Su, Mo, and Guibas]{Qi2017a}
Charles~R. Qi, Hao Su, Kaichun Mo, and Leonidas~J. Guibas.
\newblock {PointNet}: Deep learning on point sets for {3D} classification and segmentation.
\newblock In \emph{CVPR}, 2017{\natexlab{a}}.

\bibitem[Qi et~al.(2017{\natexlab{b}})Qi, Yi, Su, and Guibas]{Qi2017}
Charles~R. Qi, Li Yi, Hao Su, and Leonidas~J. Guibas.
\newblock {PointNet++}: Deep hierarchical feature learning on point sets in a metric space.
\newblock In \emph{NeurIPS}, 2017{\natexlab{b}}.

\bibitem[Qian et~al.(2022)Qian, Li, Peng, Mai, Hammoud, Elhoseiny, and Ghanem]{Qian2022PointNeXt}
Guocheng Qian, Yuchen Li, Houwen Peng, Jinjie Mai, Hasan Hammoud, Mohamed Elhoseiny, and Bernard Ghanem.
\newblock {PointNeXt}: Revisiting {PointNet++} with improved training and scaling strategies.
\newblock In \emph{NeurIPS}, 2022.

\bibitem[Reichardt et~al.(2026)Reichardt, Ebert, and Wasenm{\"u}ller]{Reichardt2026PointTransformerX}
Laurenz Reichardt, Nikolas Ebert, and Oliver Wasenm{\"u}ller.
\newblock {PointTransformerX}: Portable and efficient {3D} point cloud processing without sparse algorithms.
\newblock In \emph{Proceedings of the IEEE/CVF Conference on Computer Vision and Pattern Recognition Workshops}, 2026.

\bibitem[Robert et~al.(2023)Robert, Raguet, and Landrieu]{Robert2023SuperpointTransformer}
Damien Robert, Hugo Raguet, and Lo{\"i}c Landrieu.
\newblock Efficient {3D} semantic segmentation with superpoint transformer.
\newblock In \emph{ICCV}, 2023.

\bibitem[Rozenberszki et~al.(2022)Rozenberszki, Litany, and Dai]{Rozenberszki2022}
David Rozenberszki, Or Litany, and Angela Dai.
\newblock Language-grounded indoor {3D} semantic segmentation in the wild.
\newblock In \emph{ECCV}, 2022.

\bibitem[Shi et~al.(2022)Shi, Li, and Ma]{Shi2022PillarNet}
Guangsheng Shi, Ruifeng Li, and Chao Ma.
\newblock {PillarNet}: Real-time and high-performance pillar-based {3D} object detection.
\newblock In \emph{ECCV}, 2022.

\bibitem[Su et~al.(2024)Su, Ahmed, Lu, Pan, Bo, and Liu]{Su2024}
Jianlin Su, Murtadha Ahmed, Yu Lu, Shengfeng Pan, Wen Bo, and Yunfeng Liu.
\newblock {RoFormer}: Enhanced transformer with rotary position embedding.
\newblock \emph{Neurocomputing}, 2024.

\bibitem[Sun et~al.(2020)Sun, Kretzschmar, Dotiwalla, Chouard, Patnaik, Tsui, Guo, Zhou, Chai, Caine, Vasudevan, Han, Ngiam, Zhao, Timofeev, Ettinger, Krivokon, Gao, Joshi, Zhang, Shlens, Chen, and Anguelov]{Sun2020Waymo}
Pei Sun, Henrik Kretzschmar, Xerxes Dotiwalla, Aur{\'e}lien Chouard, Vijaysai Patnaik, Paul Tsui, James Guo, Yin Zhou, Yuning Chai, Benjamin Caine, Vijay Vasudevan, Wei Han, Jiquan Ngiam, Hang Zhao, Aleksei Timofeev, Scott Ettinger, Maxim Krivokon, Amy Gao, Aditya Joshi, Yu Zhang, Jonathon Shlens, Zhifeng Chen, and Dragomir Anguelov.
\newblock Scalability in perception for autonomous driving: {Waymo Open Dataset}.
\newblock In \emph{CVPR}, 2020.

\bibitem[Sun et~al.(2022)Sun, Tan, Wang, Liu, Xia, Leng, and Anguelov]{Sun2022}
Pei Sun, Mingxing Tan, Weiyue Wang, Chenxi Liu, Fei Xia, Zhaoqi Leng, and Dragomir Anguelov.
\newblock {SWFormer}: Sparse window transformer for {3D} object detection in point clouds.
\newblock In \emph{ECCV}, 2022.

\bibitem[Tang et~al.(2020)Tang, Liu, Zhao, Lin, Lin, Wang, and Han]{Tang2020}
Haotian Tang, Zhijian Liu, Shengyu Zhao, Yujun Lin, Ji Lin, Hanrui Wang, and Song Han.
\newblock Searching efficient 3d architectures with sparse point-voxel convolution.
\newblock In \emph{ECCV}, 2020.

\bibitem[Thomas et~al.(2019)Thomas, Qi, Deschaud, Marcotegui, Goulette, and Guibas]{Thomas2019}
Hugues Thomas, Charles~R. Qi, Jean-Emmanuel Deschaud, Beatriz Marcotegui, Fran\c{c}ois Goulette, and Leonidas~J. Guibas.
\newblock {KPConv}: Flexible and deformable convolution for point clouds.
\newblock In \emph{ICCV}, 2019.

\bibitem[Tran et~al.(2025)Tran, Nguyen, Tran, Barz, Doan, Wattenhofer, Vien, Niepert, Sonntag, and Swoboda]{Tran2025GitMerge3D}
Tuan~Anh Tran, Duy M.~H. Nguyen, Hoai-Chau Tran, Michael Barz, Khoa~D. Doan, Roger Wattenhofer, Ngo~Anh Vien, Mathias Niepert, Daniel Sonntag, and Paul Swoboda.
\newblock How many tokens do {3D} point cloud transformer architectures really need?
\newblock In \emph{NeurIPS}, 2025.

\bibitem[Vaswani et~al.(2017)Vaswani, Shazeer, Parmar, Uszkoreit, Jones, Gomez, Kaiser, and Polosukhin]{Vaswani2017}
Ashish Vaswani, Noam Shazeer, Niki Parmar, Jakob Uszkoreit, Llion Jones, Aidan~N Gomez, {\L}ukasz Kaiser, and Illia Polosukhin.
\newblock Attention is all you need.
\newblock In \emph{NeurIPS}, 2017.

\bibitem[Wang et~al.(2023)Wang, Shi, Shi, Lei, Wang, He, Schiele, and Wang]{Wang2023DSVT}
Haiyang Wang, Chen Shi, Shaoshuai Shi, Meng Lei, Sen Wang, Di He, Bernt Schiele, and Liwei Wang.
\newblock {DSVT}: Dynamic sparse voxel transformer with rotated sets.
\newblock In \emph{CVPR}, 2023.

\bibitem[Wang(2023)]{Wang2023}
Peng-Shuai Wang.
\newblock {OctFormer}: Octree-based transformers for {3D} point clouds.
\newblock \emph{ACM Trans. Graph. (SIGGRAPH)}, 42\penalty0 (4), 2023.

\bibitem[Wang et~al.(2017)Wang, Liu, Guo, Sun, and Tong]{Wang2017}
Peng-Shuai Wang, Yang Liu, Yu-Xiao Guo, Chun-Yu Sun, and Xin Tong.
\newblock {O-CNN}: Octree-based convolutional neural networks for {3D} shape analysis.
\newblock \emph{ACM Trans. Graph. (SIGGRAPH)}, 36\penalty0 (4), 2017.

\bibitem[Wang et~al.(2018)Wang, Sun, Liu, and Tong]{Wang2018a}
Peng-Shuai Wang, Chun-Yu Sun, Yang Liu, and Xin Tong.
\newblock {Adaptive O-CNN}: A patch-based deep representation of {3D} shapes.
\newblock \emph{ACM Trans. Graph. (SIGGRAPH ASIA)}, 37\penalty0 (6), 2018.

\bibitem[Wang et~al.(2022)Wang, Liu, and Tong]{Wang2022}
Peng-Shuai Wang, Yang Liu, and Xin Tong.
\newblock Dual octree graph networks for learning adaptive volumetric shape representations.
\newblock \emph{ACM Trans. Graph. (SIGGRAPH)}, 41\penalty0 (4), 2022.

\bibitem[Wei et~al.(2025)Wei, Wang, Zhou, Chen, and Peng-Shuai]{wei2025octgpt}
Si-Tong Wei, Rui-Huan Wang, Chuan-Zhi Zhou, Baoquan Chen, and Wang Peng-Shuai.
\newblock Octgpt: Octree-based multiscale autoregressive models for 3d shape generation.
\newblock In \emph{SIGGRAPH}, 2025.

\bibitem[Wu et~al.(2022)Wu, Lao, Jiang, Liu, and Zhao]{Wu2022}
Xiaoyang Wu, Yixing Lao, Li Jiang, Xihui Liu, and Hengshuang Zhao.
\newblock Point transformer v2: Grouped vector attention and partition-based pooling.
\newblock In \emph{NeurIPS}, 2022.

\bibitem[Wu et~al.(2024)Wu, Jiang, Wang, Liu, Liu, Qiao, Ouyang, He, and Zhao]{Wu2024}
Xiaoyang Wu, Li Jiang, Peng-Shuai Wang, Zhijian Liu, Xihui Liu, Yu Qiao, Wanli Ouyang, Tong He, and Hengshuang Zhao.
\newblock Point transformer v3: Simpler faster stronger.
\newblock In \emph{CVPR}, 2024.

\bibitem[Wu et~al.(2015)Wu, Song, Khosla, Yu, Zhang, Tang, and Xiao]{Wu2015}
Zhirong Wu, Shuran Song, Aditya Khosla, Fisher Yu, Linguang Zhang, Xiaoou Tang, and Jianxiong Xiao.
\newblock {3D ShapeNets}: A deep representation for volumetric shape modeling.
\newblock In \emph{CVPR}, 2015.

\bibitem[Yang et~al.(2025)Yang, Guo, Xiong, Liu, Pan, Wang, Tong, and Guo]{Yang2023Swin3D}
Yu-Qi Yang, Yu-Xiao Guo, Jian-Yu Xiong, Yang Liu, Hao Pan, Peng-Shuai Wang, Xin Tong, and Baining Guo.
\newblock {Swin3D}: A pretrained transformer backbone for {3D} indoor scene understanding.
\newblock \emph{Comput. Vis. Media}, 11\penalty0 (1), 2025.

\bibitem[Yilmaz et~al.(2026)Yilmaz, Kruse, H{\"o}fer, de~Geus, and Leibe]{Yilmaz2026Volt}
Kadir Yilmaz, Adrian Kruse, Tristan H{\"o}fer, Daan de Geus, and Bastian Leibe.
\newblock Volume transformer: Revisiting vanilla transformers for {3D} scene understanding.
\newblock In \emph{ECCV}, 2026.

\bibitem[Yin et~al.(2021)Yin, Zhou, and Kr{\"a}henb{\"u}hl]{Yin2021CenterPoint}
Tianwei Yin, Xingyi Zhou, and Philipp Kr{\"a}henb{\"u}hl.
\newblock Center-based {3D} object detection and tracking.
\newblock In \emph{CVPR}, 2021.

\bibitem[Yue et~al.(2026)Yue, Robert, Wang, Hong, Wegner, Rupprecht, and Schindler]{Yue2026LitePT}
Yuanwen Yue, Damien Robert, Jianyuan Wang, Sunghwan Hong, Jan~Dirk Wegner, Christian Rupprecht, and Konrad Schindler.
\newblock {LitePT}: Lighter yet stronger point transformer.
\newblock In \emph{CVPR}, 2026.

\bibitem[Zhang et~al.(2023)Zhang, Tang, Niessner, and Wonka]{Zhang2023a}
Biao Zhang, Jiapeng Tang, Matthias Niessner, and Peter Wonka.
\newblock {3DShape2VecSet}: A {3D} shape representation for neural fields and generative diffusion models.
\newblock \emph{ACM Trans. Graph. (SIGGRAPH)}, 42\penalty0 (4), 2023.

\bibitem[Zhao et~al.(2021)Zhao, Jiang, Jia, Torr, and Koltun]{Zhao2021}
Hengshuang Zhao, Li Jiang, Jiaya Jia, Philip Torr, and Vladlen Koltun.
\newblock Point transformer.
\newblock In \emph{ICCV}, 2021.

\bibitem[Zheng et~al.(2020)Zheng, Zhang, Li, Tang, Gao, and Zhou]{Zheng2019Structured3D}
Jia Zheng, Junfei Zhang, Jing Li, Rui Tang, Shenghua Gao, and Zihan Zhou.
\newblock {Structured3D}: A large photo-realistic dataset for structured {3D} modeling.
\newblock In \emph{ECCV}, 2020.

\bibitem[Zhu et~al.(2021)Zhu, Zhou, Wang, Hong, Ma, Li, Li, and Lin]{Zhu2021Cylinder3D}
Xinge Zhu, Hui Zhou, Tai Wang, Fangzhou Hong, Yuexin Ma, Wei Li, Hongsheng Li, and Dahua Lin.
\newblock Cylindrical and asymmetrical {3D} convolution networks for {LiDAR} segmentation.
\newblock In \emph{CVPR}, 2021.

\end{thebibliography}

}
\end{document}